\documentclass[letterpaper]{article} 
\usepackage{aaai2027}  
\usepackage[hyphens]{url}  
\usepackage{graphicx} 
\usepackage{natbib}  
\usepackage{caption} 
\usepackage{amsmath}
\usepackage{amssymb}
\usepackage{booktabs}
\usepackage{multirow}
\usepackage{colortbl}
\definecolor{backbonerow}{HTML}{F0F7FF}

\title{PERSIST: Per-Transition Scoring with Class-Conditional Inter-Layer Statistics for Out-of-Distribution Detection}
\author{
    Chuanjie Cheng,
    Chenxi Liu,
    Ningkang Peng,
    Yanhui Gu\corresponding
}
\affiliations{
    School of Computer and Electronic Information/School of Artificial Intelligence, Nanjing Normal University\\
    252202053@njnu.edu.cn, 252202054@njnu.edu.cn, nkpeng@nnu.edu.cn, gu@njnu.edu.cn
}

\begin{document}

\maketitle

\begin{abstract}
Most post-hoc out-of-distribution (OOD) detectors score final outputs or individual hidden states. Yet an OOD input can produce a familiar prediction through unusual changes between layers. A transition can be common within one in-distribution (ID) class and rare when all ID classes are pooled. We propose \textbf{PERSIST}, an ID-only post-hoc detector for frozen classifiers. PERSIST learns class-specific transition patterns and scores each transition against the classifier's top predicted classes. It combines this evidence with a score from the final logits, using held-out ID data for calibration. With a ViT-B/16 fine-tuned on CIFAR-100, PERSIST achieves \textbf{97.81\% AUROC} and \textbf{9.27\% FPR95}, averaged over six OOD datasets. Under full-spectrum ImageNet-1K evaluation with frozen CLIP, PERSIST outperforms the compared baselines on both near and far OOD.
\end{abstract}


\section{Introduction}
Deep classifiers deployed in open environments often assign confident in-distribution (ID) predictions to out-of-distribution (OOD) inputs. Most post-hoc detectors score final outputs or individual hidden states. Yet a familiar prediction can be the endpoint of an atypical path. ID and OOD inputs may produce similar outputs even when their representations change differently across layers.

\begin{figure}[t]
\centering
\includegraphics[width=\columnwidth]{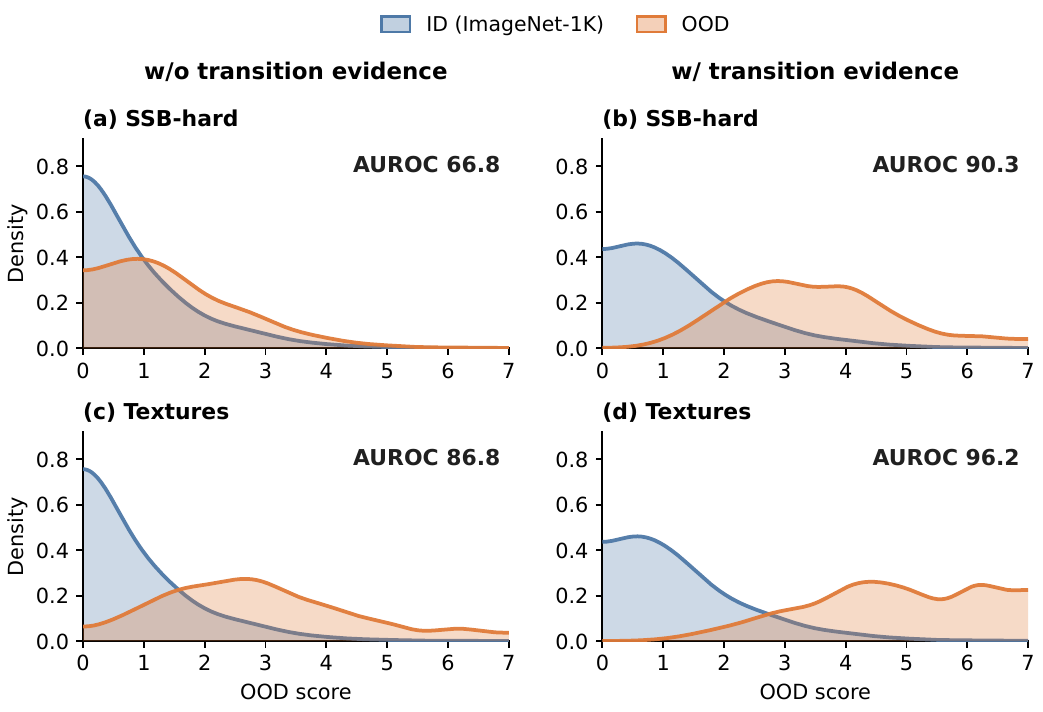}
\caption{OOD score distributions for ImageNet-1K (ID), SSB-hard, and
Textures using frozen CLIP ViT-B/16. The left panels show scores derived
from the final logits alone. The right panels combine the same logit-based
evidence with inter-layer transition evidence.}
\label{fig:endpoint_transition}
\end{figure}

Inter-layer transitions describe how representations change between selected layers. Prior work has shown that irregular transformations can expose OOD inputs~\citep{jelenic2023blood}. Figure~\ref{fig:endpoint_transition} shows that adding transition evidence to the final-output score improves ID--OOD separation on SSB-hard and Textures. The difficulty is deciding which changes count as unusual. A globally rare transition may be typical for one of the classifier's top predicted classes. A globally common transition may fit all of those classes poorly. Scoring by global rarity can therefore penalize a change that fits the prediction and overlook one that fits it poorly. We ask how well each transition fits the classes supported by the final logits.

We propose \textbf{PERSIST}, an ID-only post-hoc detector for frozen classifiers. For each ID class, we learn how representations typically change across layers. At test time, the classifier's top predictions define the candidate set, and PERSIST scores each transition against the best-fitting class in that set. We sum the resulting mismatches across layers and combine the aggregate with a score from the final logits, using held-out ID data for calibration.

With CIFAR-100 as ID, PERSIST lowers mean FPR95 across six OOD datasets by \mbox{\textbf{9.11 percentage points}} compared with a matched variant that fits a single global model for each transition. PERSIST also outperforms a matched variant that replaces inter-layer transitions with individual layer states. On ImageNet-1K, PERSIST with frozen CLIP yields higher AUROC and lower FPR95 than the baselines on both near and far OOD under the full-spectrum protocol.

We make three contributions:
\begin{itemize}
    \item We identify a limitation of global transition scoring for OOD detection. A transition that is rare overall can be typical for a particular ID class, and a common transition can be atypical for the classes favored by the classifier.
    \item We propose PERSIST, an ID-only post-hoc detector that scores inter-layer transitions against the class-specific patterns of a frozen classifier's top predicted classes.
    \item We quantify \textbf{semantic path fragmentation}, the extra cost of requiring a single class to explain all transitions. Compared with CIFAR-100 ID samples, OOD samples in the balanced set switch best-fitting classes more often and tend to incur higher fragmentation costs.
\end{itemize}

\section{Related Work}

\subsection{Out-of-Distribution Detection}
Post-hoc OOD detectors build on pretrained classifiers. Early methods use confidence scores or open-set calibration~\citep{bendale2016openmax,hendrycks2017baseline,liang2018odin,liu2020energy}. Later work uses distances and statistics in feature space~\citep{lee2018mahalanobis,sastry2020gram,sun2022knn} or models the subspace occupied by ID features~\citep{wang2022vim,ammar2023neco}. Gradient norms and logit distributions provide further signals for OOD detection~\citep{huang2021gradnorm,liang2025logitgap}.

Some post-hoc methods reshape activations or class projections before scoring~\citep{sun2021react,djurisic2023ash,ahn2023line,xu2023vra,xu2023scale,zhao2024optfs}. Others adjust model weights after training, for example through sparsification or low-rank approximation~\citep{sun2022dice,li2024setar,granz2024weiper}. Vision--language models also support zero- and few-shot detection through image--text alignment and prompt learning~\citep{ming2022mcm,wang2023clipn,miyai2023locoop}.

Training-based approaches use auxiliary outliers or learn representations through self-supervised and contrastive objectives~\citep{hendrycks2019oe,tack2020csi,sehwag2021ssd}. Other methods use group-wise classification or prototype-based objectives~\citep{huang2021mos,ming2022cider,lu2024palm}. Generalized ODIN learns a decomposed confidence head using ID data~\citep{hsu2020godin}. PERSIST fits class-conditional transition models to representations extracted from a frozen classifier using labeled ID data.

Near-OOD detection remains difficult when ID and OOD classes are semantically close, even with large-scale pretraining~\citep{fort2021limits}. OpenOOD provides standardized benchmarks~\citep{yang2022openood}, and subsequent work considers model-specific rejection~\citep{averly2023unified} and full-spectrum detection under semantic and covariate shifts~\citep{zhang2023openood}. We evaluate PERSIST under standard semantic-OOD protocols and also conduct a full-spectrum evaluation on ImageNet-1K.

\subsection{Cross-Depth OOD Evidence}
Cross-depth OOD detectors draw on layer representations or classifier outputs at different depths. Mahalanobis detection estimates class-conditional feature statistics across layers~\citep{lee2018mahalanobis}, and C2IR derives class-dependent representation patterns from synthetic impressions~\citep{chen2023c2ir}. \citet{ndiour2020subspace} score inputs using reconstruction error in a low-dimensional feature model. X-Mahalanobis combines features from multiple Transformer layers before scoring~\citep{wei2026x}, while \citet{mezadelajara2025mysteries} use an entropy criterion to select layers that provide complementary information. MOOD~\citep{lin2021mood} uses intermediate classifiers to reduce inference cost, choosing an exit depth based on input complexity and computing the OOD score from the classifier at that exit.

BLOOD uses the Jacobian of a between-layer transformation to measure local smoothness and obtain a class-agnostic OOD score~\citep{jelenic2023blood}. PERSIST learns how representations typically change between selected layers for each ID class. At test time, the classifier's final predictions define a set of top-ranked candidate classes, and PERSIST scores each transition against the best-fitting class in that set.

\begin{figure*}[t]
\centering
\begingroup
\makeatletter
\ifdefined\Gread@transgroupfalse
  \let\Gread@transgrouptrue\Gread@transgroupfalse
\fi
\makeatother
\includegraphics[width=\textwidth,trim=9 49 56 5,clip]{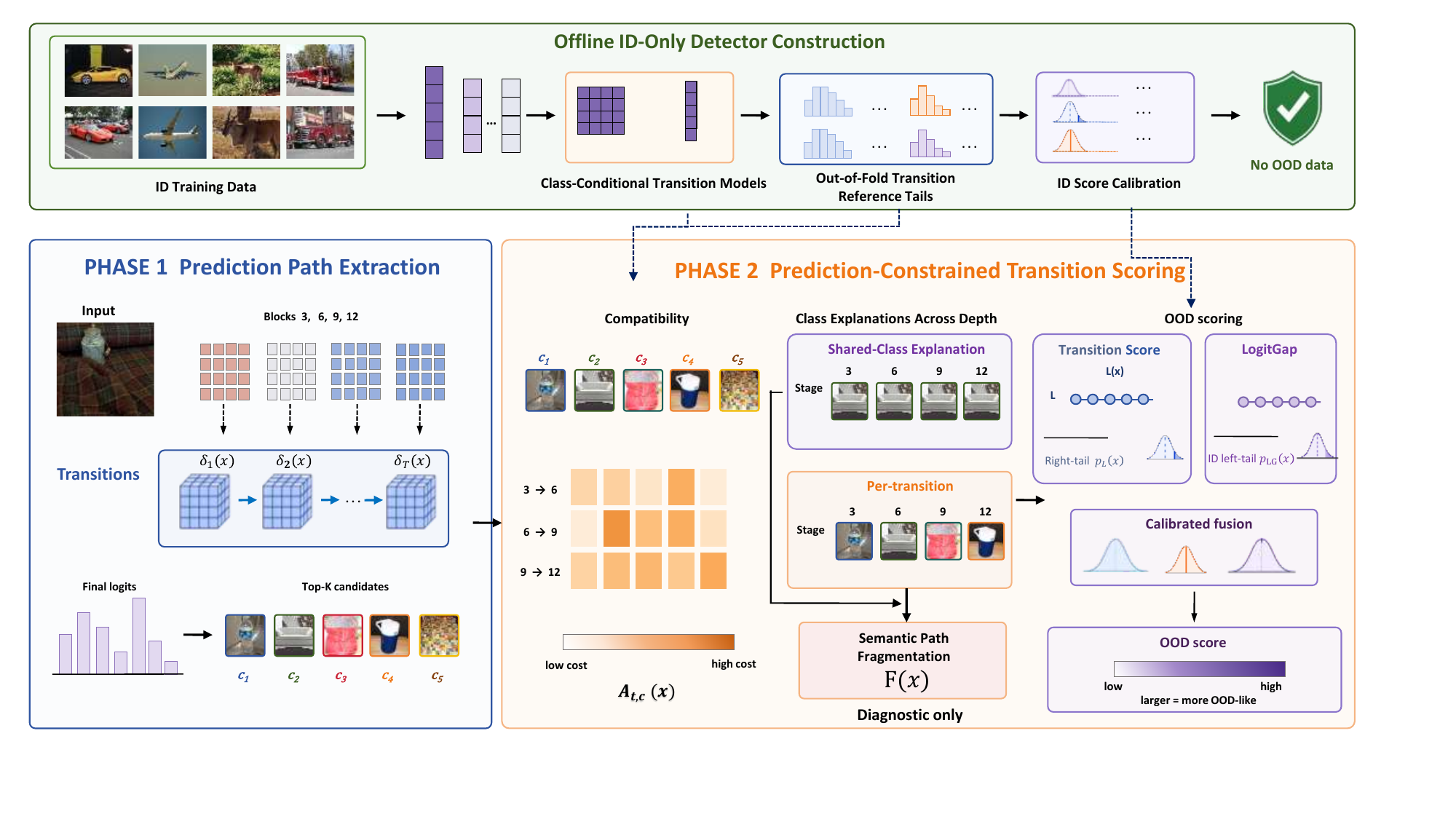}
\endgroup
\caption{Overview of PERSIST. PERSIST extracts inter-layer transitions and
selects the top-\(k\) candidate classes from the final logits. It matches
each transition to its best-fitting candidate, sums the mismatch costs,
and fuses the calibrated transition and LogitGap scores for OOD detection.}
\label{fig:framework}
\end{figure*}

\section{Preliminary}

Let $\mathcal{D}_{\mathrm{tr}}=\{(x_i,y_i)\}_{i=1}^{N_{\mathrm{tr}}}$ denote a labeled in-distribution (ID) training set for a $C$-class classification problem, and let $f_\theta:\mathcal{X}\rightarrow\mathbb{R}^C$ be a classifier frozen before constructing PERSIST. A disjoint held-out ID set $\mathcal{D}_{\mathrm{cal}}$ is reserved for final score calibration.

Consider an ordered set of selected network blocks
$\mathcal{L}=\{\ell_1,\ldots,\ell_M\}$, where
$\ell_1<\cdots<\ell_M$. Let $h_{\ell_t}(x)\in\mathbb{R}^d$ denote the representation of input $x$ at block $\ell_t$; for a Vision Transformer, it is the corresponding CLS representation. With $T=M-1$, we represent the change between two successive selected blocks by its normalized direction:
\begin{equation}
\delta_t(x)=\frac{h_{\ell_{t+1}}(x)-h_{\ell_t}(x)}
{\|h_{\ell_{t+1}}(x)-h_{\ell_t}(x)\|_2},
\quad t=1,\ldots,T.
\label{eq:transition}
\end{equation}
Normalization focuses the detector on the direction of representation evolution and reduces scale differences across depth. Let $z(x)=f_\theta(x)$ denote the final logits, and let $\mathcal{C}_k(x)$ contain the $k$ classes with the largest logits. These classes define the candidate explanations considered by PERSIST at inference.

\section{Method}

Figure~\ref{fig:framework} summarizes PERSIST. We score each transition against the classes favored by the final prediction and sum the minimum mismatch costs across transitions. The same costs are used to quantify semantic path fragmentation.

\subsection{Class-Conditional Transition Compatibility}

Different ID classes may undergo distinct but valid changes across the same network depths. We therefore model every selected transition conditionally on class. A query transition can be incompatible with a class in two complementary ways: it may leave the class's familiar directional subspace, or it may remain inside that subspace while using its directions atypically.

For transition $t$ and class $c$, we stack the normalized transition directions of the $N_c$ training samples with $y_i=c$ into $D_{t,c}\in\mathbb{R}^{N_c\times d}$. Let $B_{t,c}\in\mathbb{R}^{r\times d}$ contain the first $r$ right singular vectors of the uncentered matrix $D_{t,c}$ as orthonormal rows. Because the inputs to the decomposition are normalized directions, the retained subspace captures recurring class-specific directions of change.

For a query transition, let $a_{t,c}(x)=B_{t,c}\delta_t(x)$. Its departure from the retained class subspace is measured by
\begin{equation}
d_{t,c}^{\perp}(x)=
\sqrt{\max\{0,1-\|a_{t,c}(x)\|_2^2\}}.
\label{eq:orthogonal-distance}
\end{equation}
Since $\delta_t(x)$ has unit norm and the rows of $B_{t,c}$ are orthonormal, $d_{t,c}^{\perp}(x)$ is the magnitude of the component not explained by the class-specific subspace.

Remaining inside the subspace does not guarantee a typical transition. We therefore estimate the coordinate-wise median $m_{t,c,j}$ and median absolute deviation $s_{t,c,j}$ from class-$c$ training transitions and define
\begin{equation}
d_{t,c}^{\mathrm{coef}}(x)=\sum_{j=1}^{r}
\frac{|a_{t,c,j}(x)-m_{t,c,j}|}
{s_{t,c,j}+\epsilon_{\mathrm{mad}}}.
\label{eq:coefficient-distance}
\end{equation}
Here, $\epsilon_{\mathrm{mad}}>0$ prevents division by zero. The residual term detects unfamiliar directions, whereas the coefficient term detects atypical use of familiar directions.

Because raw distances vary across transitions, we normalize each distance relative to ID behavior at the same depth. We divide $\mathcal{D}_{\mathrm{tr}}$ into $K$ stratified folds. Each held-out sample is scored using its true-class model fitted on the remaining folds, producing depth-specific reference sets $\mathcal{R}_t^\perp$ and $\mathcal{R}_t^{\mathrm{coef}}$. The final class-conditional models are then refitted using the complete training set.

For $s\in\{\perp,\mathrm{coef}\}$ and an observed distance $u$, its empirical right-tail rank is
\begin{equation}
\widehat P_t^s(u)=
\frac{1+\sum_{v\in\mathcal{R}_t^s}\mathbf{1}[v \ge u]}
{|\mathcal{R}_t^s|+1}.
\label{eq:reference-tail}
\end{equation}
This rank transformation supplies a shared scale at each depth without removing the class information encoded in the original distance. We use it as empirical normalization rather than as a formal conformal p-value.

We combine the two tail ranks into a single transition--class cost:
\begin{equation}
A_{t,c}(x)=-\log\!\left[
\widehat P_t^\perp(d_{t,c}^\perp(x))
\left(
\widehat P_t^{\mathrm{coef}}(d_{t,c}^{\mathrm{coef}}(x))
\right)^{\lambda_{\mathrm{coef}}}
\right].
\label{eq:transition-cost}
\end{equation}
Here, $\lambda_{\mathrm{coef}}>0$ balances the within-subspace deviation. A larger $A_{t,c}(x)$ means that class $c$ provides a poorer ID explanation for transition $t$.

\subsection{Prediction-Constrained Path Scoring}

Fixing every transition to the final Top-1 class is too restrictive because the classifier itself may be uncertain or incorrect. Searching over all classes is too permissive because an unrelated class may explain an OOD transition. PERSIST therefore restricts the candidate explanations to the final Top-$k$ classes $\mathcal{C}_k(x)$.

Each transition independently selects its best explanation within this set, and the resulting costs are accumulated across depth:
\begin{equation}
L(x)=
\sum_{t=1}^{T}
\min_{c\in\mathcal{C}_k(x)}A_{t,c}(x).
\label{eq:local-score}
\end{equation}
This local matching allows different stages to favor different plausible classes rather than forcing the entire path to inherit a potentially incorrect Top-1 prediction. Thus, $L(x)$ measures accumulated local incompatibility and does not require one class to explain the entire path. Summation across depth captures weak deviations that may be inconclusive at one transition but persist along the path. Because the empirical rank transformation aligns the scales across transitions, we use uniform aggregation without additional depth weights.

To retain complementary information from the final prediction, we combine $L(x)$ with the LogitGap statistic of \citet{liang2025logitgap}, using $N=\lceil0.2C\rceil$ as in its original definition. For sorted logits $z'_1\geq\cdots\geq z'_C$, it is
\[
g_{\mathrm{LG}}(x)=z'_1-\frac{1}{N-1}\sum_{j=2}^{N}z'_j.
\]
Unlike the transition-level ranks in Equation~\ref{eq:reference-tail}, which only normalize distance scales, the following sample-level ranks are computed on the independent calibration set and support finite-sample error control. On $\mathcal{D}_{\mathrm{cal}}$, add-one empirical ranks produce a right-tail value $p_L(x)$ for the transition score and a left-tail value $p_{\mathrm{LG}}(x)$ for LogitGap. We then define $m(x)=\min\{p_L(x),p_{\mathrm{LG}}(x)\}$ and
\begin{equation}
S_{\mathrm{PERSIST}}(x)=-\log m(x).
\label{eq:persist-score}
\end{equation}

\paragraph{Proposition 1 (Finite-sample ID error control).}
Suppose that a test ID input $x$ and the samples in $\mathcal{D}_{\mathrm{cal}}$ are exchangeable, and that the transition model and all hyperparameters are fixed before calibration. Define
\[
p_{\mathrm{PERSIST}}(x)
=\min\{1,2\min(p_L(x),p_{\mathrm{LG}}(x))\}.
\]
Then, for any $\alpha\in[0,1]$,
\[
\Pr_{\mathrm{ID}}\!\left[p_{\mathrm{PERSIST}}(x)\leq\alpha\right]
\leq\alpha.
\]
Thus, rejecting an input when $p_{\mathrm{PERSIST}}(x)\leq\alpha$ controls the ID false-positive probability at level $\alpha$, without assuming independence between the transition and endpoint scores.

\emph{Proof.}
The add-one empirical ranks $p_L(x)$ and $p_{\mathrm{LG}}(x)$ are each marginally super-uniform under exchangeability. For $0\le\alpha<1$,
\[
\begin{aligned}
&\Pr[p_{\mathrm{PERSIST}}(x)\leq\alpha]\\
&\quad=\Pr[m(x)\leq\alpha/2]\\
&\quad\leq\Pr[p_L(x)\leq\alpha/2]
  +\Pr[p_{\mathrm{LG}}(x)\leq\alpha/2]\\
&\quad\leq\alpha,
\end{aligned}
\]
where the first inequality follows from the union bound. The case $\alpha=1$ is immediate. \hfill$\square$

Since $S_{\mathrm{PERSIST}}(x)=-\log\min\{p_L(x),p_{\mathrm{LG}}(x)\}$ is monotone in the minimum tail rank, it preserves the calibrated ordering while avoiding ties introduced by Bonferroni truncation. This calibration requires neither OOD validation data nor learned fusion weights. The finite-sample guarantee applies when test ID inputs are exchangeable with the calibration distribution. Full-spectrum evaluation additionally tests covariate-shifted ID inputs beyond this assumption.

Projecting $T$ transitions onto their $k$ candidate subspaces costs $O(Tkdr)$.

\subsection{Semantic Path Fragmentation}

In Equation~\ref{eq:local-score}, each transition can choose its own best-fitting class. To analyze the trajectory, we ask how much the total cost increases when a single candidate class must explain all transitions. We call this extra cost \emph{semantic path fragmentation}:
\begin{equation}
F(x)=\min_{c\in\mathcal{C}_k(x)}
\sum_{t=1}^{T}A_{t,c}(x)
-\sum_{t=1}^{T}\min_{c\in\mathcal{C}_k(x)}A_{t,c}(x).
\label{eq:fragmentation}
\end{equation}
The first term is the minimum cost of using a shared class, and the second is the transition-wise score $L(x)$. Thus, $F(x)\geq 0$, with equality exactly when a candidate class minimizes the cost at every transition.

Even when the best-fitting class changes across transitions, $F(x)$ can remain small if one candidate class is nearly optimal at every transition. A low $L(x)$ together with a large $F(x)$ indicates that each transition fits a candidate class well, while any single class incurs a substantially higher total cost across the path. We use $F(x)$ solely as a trajectory diagnostic.

\begin{table*}[!t]
\centering
\captionsetup{skip=2pt}
\small
\setlength{\tabcolsep}{1.0pt}
\begin{tabular}{lcccccccccccccc}
\toprule
\multirow{2}{*}{Method} & \multicolumn{2}{c}{Textures} & \multicolumn{2}{c}{SVHN} & \multicolumn{2}{c}{CIFAR-10} & \multicolumn{2}{c}{Tiny ImageNet} & \multicolumn{2}{c}{LSUN} & \multicolumn{2}{c}{Places365} & \multicolumn{2}{c}{Average} \\
& AUROC & FPR95 & AUROC & FPR95 & AUROC & FPR95 & AUROC & FPR95 & AUROC & FPR95 & AUROC & FPR95 & AUROC & FPR95 \\
\midrule
\rowcolor{backbonerow}
\multicolumn{15}{c}{\textsc{ImageNet-21K Pretrained ViT}} \\
\midrule
MSP & 96.47 & 20.08 & 91.05 & 36.74 & 90.26 & 41.80 & 86.82 & 54.01 & 92.10 & 30.83 & 88.37 & 43.31 & 90.84 & 37.80 \\
Energy & 98.56 & 6.49 & 95.71 & 20.97 & 93.20 & 37.30 & 91.06 & 45.70 & 95.56 & 19.60 & 92.65 & 34.08 & 94.46 & 27.36 \\
ViM & 99.78 & 0.31 & 96.22 & 13.57 & 94.65 & 27.41 & 96.90 & 19.04 & 96.73 & 14.22 & 98.53 & 8.47 & 97.14 & 13.84 \\
KNN & 98.34 & 7.59 & 95.95 & 19.52 & 91.82 & 44.07 & 89.44 & 52.45 & 95.17 & 21.65 & 93.39 & 30.82 & 94.02 & 29.35 \\
Mahalanobis & 99.86 & 0.48 & 81.97 & 43.75 & 92.03 & 33.54 & 98.26 & 8.49 & 71.63 & 61.52 & 98.71 & 5.71 & 90.41 & 25.58 \\
LogitGap & 98.45 & 7.12 & 95.30 & 22.25 & 92.94 & 37.87 & 90.91 & 45.81 & 95.64 & 19.41 & 92.71 & 33.29 & 94.32 & 27.62 \\
NECO & 98.86 & 5.10 & 96.30 & 16.79 & 93.88 & 32.48 & 92.14 & 41.14 & 96.17 & 16.18 & 94.24 & 25.66 & 95.27 & 22.89 \\
BLOOD & 71.84 & 77.74 & 80.59 & 50.92 & 75.77 & 65.17 & 71.48 & 79.50 & 94.03 & 25.36 & 77.05 & 64.15 & 78.46 & 60.47 \\
X-Maha & 99.70 & 0.40 & 97.76 & 10.19 & \textbf{94.83} & \textbf{26.63} & 95.77 & 25.14 & 97.23 & 12.38 & 98.21 & 9.65 & 97.25 & 14.07 \\
\textbf{PERSIST (ours)} & \textbf{99.96} & \textbf{0.07} & \textbf{99.26} & \textbf{2.85} & 88.63 & 49.02 & \textbf{99.94} & \textbf{0.16} & \textbf{99.13} & \textbf{3.46} & \textbf{99.96} & \textbf{0.07} & \textbf{97.81} & \textbf{9.27} \\
\midrule
\rowcolor{backbonerow}
\multicolumn{15}{c}{\textsc{CLIP-ViT-B/16}} \\
\midrule
MCM & 70.65 & 82.44 & 83.65 & 39.95 & 74.19 & 69.80 & 62.02 & 91.05 & 85.34 & 45.74 & 57.61 & 91.32 & 72.24 & 70.05 \\
Energy & 61.78 & 91.38 & 68.35 & 62.89 & 74.61 & 72.16 & 78.33 & 76.82 & 58.35 & 74.84 & 76.64 & 77.32 & 69.67 & 75.90 \\
ViM & 66.07 & 88.37 & 70.22 & 61.47 & 74.89 & 72.29 & 79.80 & 74.16 & 59.06 & 74.14 & 80.50 & 71.43 & 71.76 & 73.64 \\
KNN & 99.97 & 0.09 & 94.69 & 19.15 & 73.40 & 72.45 & 98.79 & 5.78 & 78.58 & 51.77 & 99.99 & 0.05 & 90.90 & 24.88 \\
Mahalanobis & 99.98 & 0.09 & 97.46 & 10.02 & 76.80 & 71.03 & 98.99 & 4.95 & 81.87 & 42.89 & \textbf{100.00} & 0.01 & 92.52 & 21.50 \\
LogitGap & 72.37 & 80.92 & 84.34 & 34.84 & 75.85 & \textbf{65.47} & 63.11 & 91.61 & 85.77 & 39.94 & 58.85 & 91.95 & 73.38 & 67.46 \\
NECO & 95.11 & 23.42 & 81.04 & 51.89 & \textbf{79.25} & 66.88 & 88.01 & 57.36 & 82.57 & 43.71 & 95.76 & 20.76 & 86.96 & 44.00 \\
BLOOD & 97.62 & 11.92 & 47.82 & 86.94 & 56.10 & 91.86 & 80.11 & 75.87 & 27.32 & 98.15 & 99.97 & 0.01 & 68.16 & 60.79 \\
X-Maha & \textbf{100.00} & \textbf{0.00} & 99.33 & 2.83 & 77.36 & 71.91 & 99.89 & 0.44 & 91.17 & 24.74 & \textbf{100.00} & \textbf{0.00} & 94.63 & 16.65 \\
\textbf{PERSIST (ours)} & \textbf{100.00} & \textbf{0.00} & \textbf{99.97} & \textbf{0.07} & 72.29 & 71.58 & \textbf{100.00} & \textbf{0.00} & \textbf{99.78} & \textbf{1.03} & \textbf{100.00} & \textbf{0.00} & \textbf{95.34} & \textbf{12.11} \\
\bottomrule
\end{tabular}
\caption{OOD detection performance on CIFAR-100 (ID) and six OOD datasets.}
\label{tab:main_ood}
\end{table*}

\begin{table*}[!t]
\centering
\captionsetup{skip=2pt}
\small
\setlength{\tabcolsep}{3.55pt}
\begin{tabular}{lcccccccccccc}
\toprule
\multirow{2}{*}{Method} & \multicolumn{2}{c}{SSB-hard} & \multicolumn{2}{c}{NINCO} & \multicolumn{2}{c}{iNaturalist} & \multicolumn{2}{c}{Textures} & \multicolumn{2}{c}{OpenImage-O} & \multicolumn{2}{c}{Overall} \\
& AUROC & FPR95 & AUROC & FPR95 & AUROC & FPR95 & AUROC & FPR95 & AUROC & FPR95 & AUROC & FPR95 \\
\midrule
\rowcolor{backbonerow}
\multicolumn{13}{c}{\textsc{ImageNet-21K Pretrained ViT}} \\
\midrule
MSP & 77.68 & 67.66 & 86.33 & 48.20 & 96.11 & 21.78 & 87.47 & 50.36 & 92.29 & 34.71 & 87.97 & 44.54 \\
Energy & 82.94 & 62.77 & 90.95 & 35.40 & 98.32 & 7.82 & 93.19 & 32.07 & 96.41 & 15.72 & 92.36 & 30.76 \\
ViM & \textbf{85.60} & \textbf{56.70} & 91.12 & 32.89 & \textbf{99.34} & \textbf{2.67} & 95.51 & 23.17 & 97.28 & 13.00 & \textbf{93.77} & 25.69 \\
KNN & 73.49 & 72.52 & 85.47 & 45.67 & 94.87 & 19.05 & 92.64 & 34.37 & 92.95 & 23.89 & 87.89 & 39.10 \\
Mahalanobis & 80.44 & 72.34 & 88.51 & 39.43 & 91.68 & 28.04 & 92.12 & 30.54 & 92.29 & 26.56 & 89.01 & 39.38 \\
LogitGap & 83.27 & 60.34 & 90.57 & 36.54 & 98.17 & 8.11 & 92.39 & 35.26 & 96.15 & 17.07 & 92.11 & 31.47 \\
NECO & 83.20 & 63.10 & 91.26 & 34.75 & 98.35 & 7.50 & 93.47 & 30.42 & 96.40 & 16.14 & 92.54 & 30.39 \\
BLOOD & 51.93 & 92.53 & 63.29 & 85.44 & 75.47 & 70.04 & 64.46 & 87.06 & 63.24 & 86.15 & 63.68 & 84.24 \\
X-Maha & 83.27 & 65.76 & 91.41 & 33.15 & 98.43 & 7.12 & 95.20 & 22.79 & \textbf{97.72} & \textbf{11.24} & 93.21 & 28.01 \\
\textbf{PERSIST (ours)} & 83.92 & 59.77 & \textbf{91.78} & \textbf{32.45} & 98.18 & 7.97 & \textbf{97.81} & \textbf{10.39} & 97.17 & 12.60 & \textbf{93.77} & \textbf{24.64} \\
\midrule
\rowcolor{backbonerow}
\multicolumn{13}{c}{\textsc{CLIP-ViT-B/16}} \\
\midrule
MCM & 64.92 & 83.74 & 75.07 & 72.79 & 85.65 & 58.10 & 82.04 & 70.29 & 85.74 & 56.05 & 78.68 & 68.19 \\
Energy & 58.77 & 92.31 & 70.81 & 71.52 & 84.05 & 40.62 & 69.08 & 70.51 & 82.74 & 51.54 & 73.09 & 65.30 \\
ViM & 58.92 & 92.21 & 70.68 & 71.68 & 83.68 & 40.98 & 69.11 & 70.18 & 82.73 & 51.42 & 73.02 & 65.29 \\
KNN & 67.67 & 74.32 & 61.96 & 79.52 & 63.74 & 64.34 & 70.21 & 64.21 & 69.83 & 63.75 & 66.68 & 69.23 \\
Mahalanobis & 68.19 & 75.53 & 65.86 & 77.26 & 73.78 & 51.70 & 74.48 & 54.64 & 77.53 & 52.16 & 71.97 & 62.25 \\
LogitGap & 60.45 & 91.19 & 73.35 & 69.46 & \textbf{87.99} & \textbf{36.42} & 75.08 & 66.64 & 86.49 & 46.16 & 76.67 & 61.97 \\
NECO & 60.85 & 90.61 & 71.16 & 72.14 & 85.09 & 38.31 & 76.55 & 61.56 & 86.81 & 42.77 & 76.09 & 61.08 \\
BLOOD & 49.41 & 95.39 & 49.13 & 95.36 & 49.56 & 95.50 & 48.35 & 95.15 & 48.96 & 95.56 & 49.08 & 95.39 \\
X-Maha & 67.11 & 78.78 & 67.38 & 79.58 & 76.73 & 51.20 & 83.68 & 44.86 & 81.96 & 49.76 & 75.37 & 60.83 \\
\textbf{PERSIST (ours)} & \textbf{94.20} & \textbf{19.67} & \textbf{82.43} & \textbf{60.18} & 84.76 & 44.11 & \textbf{97.30} & \textbf{12.08} & \textbf{96.76} & \textbf{12.72} & \textbf{91.09} & \textbf{29.75} \\
\bottomrule
\end{tabular}
\caption{OOD detection performance on ImageNet-1K (ID) and five OOD datasets.}
\label{tab:imagenet1k_ood}
\end{table*}
\begin{table}[t]
\centering
\small
\setlength{\tabcolsep}{3pt}
\begin{tabular*}{\columnwidth}{@{\extracolsep{\fill}}lcccc@{}}
\toprule
\multirow{2}{*}{Method} & \multicolumn{2}{c}{Far OOD} & \multicolumn{2}{c}{Near OOD} \\
\cmidrule(lr){2-3}\cmidrule(lr){4-5}
& AUROC $\uparrow$ & FPR95 $\downarrow$ & AUROC $\uparrow$ & FPR95 $\downarrow$ \\
\midrule
MCM         & 77.34 & 70.67 & 61.05 & 84.62 \\
Energy      & 69.41 & 66.84 & 54.89 & 88.57 \\
Mahalanobis & 56.46 & 72.15 & 49.83 & 86.75 \\
ViM         & 68.95 & 67.07 & 54.63 & 88.68 \\
X-Maha      & 54.00 & 72.36 & 47.76 & 87.20 \\
\midrule
\textbf{PERSIST (ours)}
            & \textbf{79.54}
            & \textbf{54.44}
            & \textbf{62.11}
            & \textbf{65.98} \\
\bottomrule
\end{tabular*}
\caption{Full-spectrum OOD detection on ImageNet-1K using a frozen CLIP ViT-B/16, with covariate-shifted ImageNet variants treated as ID.}
\label{tab:clip_full_spectrum}
\end{table}
\section{Experiments}

\subsection{Experimental Setup}

\paragraph{Datasets and protocols.}
We evaluate on CIFAR-100 and ImageNet-1K~\citep{krizhevsky2009learning,deng2009imagenet}. CIFAR OOD sets are Textures, SVHN, CIFAR-10, Tiny ImageNet, LSUN, and Places365~\citep{cimpoi2014textures,netzer2011svhn,le2015tiny,yu2015lsun,zhou2017places}. ImageNet uses SSB-hard and NINCO as near OOD and iNaturalist, Textures, and OpenImage-O as far OOD~\citep{vaze2022ssb,bitterwolf2023ninco,vanhorn2018inaturalist,wang2022vim}. Full-spectrum evaluation additionally treats ImageNet-C/R/V2 as ID~\citep{averly2023unified,zhang2023openood}.

\paragraph{Models and data splits.}
We use an ImageNet-21K-pretrained ViT-B/16 fine-tuned on the target ID data and a frozen CLIP ViT-B/16. PERSIST uses CLS representations from blocks 3, 6, 9, and 12, out-of-fold reference scores from five folds, the top five predicted classes, subspace rank $r=8$, and $\lambda_{\mathrm{coef}}=0.25$. For CIFAR-100, we use 44K images for transition fitting, 5K for checkpoint validation, and 1K for calibration. For ImageNet-1K, we fit on 100 training images per class, use separate sets of 4K and 1K OpenOOD ID images for validation and calibration, respectively, and reserve 45K images for ID evaluation. Where applicable, baselines use the same frozen classifier.

\paragraph{Evaluation protocol.}
We fixed the detector configuration before OOD evaluation and used only ID data for fitting and calibration. We report AUROC and FPR95 with OOD as the positive class. Following OpenOOD v1.5, we define FPR95 as the ID false-positive rate at 95\% OOD recall. Experiments were run on a single 24\,GB RTX 4090 GPU.
MCM follows its original zero-shot CLIP protocol.

\subsection{Main Results}

\paragraph{Results on CIFAR-100.}
As shown in Table~\ref{tab:main_ood}, PERSIST achieves the best average performance with both backbones. With the ImageNet-21K-pretrained ViT-B/16, PERSIST achieves 97.81\% AUROC and 9.27\% FPR95, improving upon X-Mahalanobis by 0.56 percentage points in AUROC and reducing FPR95 by 4.57 points over ViM. With frozen CLIP ViT-B/16, PERSIST reaches 95.34\% AUROC and 12.11\% FPR95, achieving 100\% AUROC on Textures, Tiny ImageNet, and Places365. CIFAR-10 remains challenging for both backbones. With the supervised ViT-B/16, PERSIST achieves 88.63\% AUROC on CIFAR-10, compared with 94.83\% for X-Mahalanobis. Of the 500 false negatives we analyzed, 442 are automobiles or trucks. In particular, 90.8\% of the missed automobiles are classified as pickup truck, a CIFAR-100 class. In representative vehicle cases, the observed transitions also closely match those of a related ID class among the top-\(k\) predictions, making these inputs difficult to distinguish from ID samples.

\paragraph{Results on ImageNet-1K.}
With the ImageNet-21K-pretrained ViT-B/16, PERSIST ties ViM for the highest
mean AUROC of 93.77\% and lowers mean FPR95 from 25.69\% to 24.64\%
(Table~\ref{tab:imagenet1k_ood}). With frozen CLIP ViT-B/16, PERSIST achieves
91.09\% mean AUROC and 29.75\% mean FPR95, improving on MCM by 12.41
percentage points in AUROC and lowering FPR95 by 31.08 percentage points
relative to X-Mahalanobis. PERSIST ranks first on both metrics on four of the
five OOD datasets, with LogitGap leading on iNaturalist. On Textures, PERSIST
achieves 97.30\% AUROC compared with 48.35\% for
BLOOD~\citep{jelenic2023blood}. BLOOD assigns higher OOD scores to larger
squared Jacobian norms, yet the median estimated squared norm is higher for
ImageNet-1K samples than for Textures samples. To reduce estimator variance,
we analytically integrate out one Gaussian probe per pair. With the original
scoring direction fixed, BLOOD's AUROC on Textures drops to 32.11\%,
suggesting that probe noise partly masked the reversed ranking.
\paragraph{Results under full-spectrum OOD detection.}
Table~\ref{tab:clip_full_spectrum} evaluates PERSIST when clean and covariate-shifted ImageNet samples are jointly treated as ID. PERSIST ranks first on all four metrics. For far OOD, it obtains 79.54\% AUROC and 54.44\% FPR95, improving the strongest competing results by 2.20 and 12.40 points. For near OOD, it reaches 62.11\% AUROC and reduces FPR95 from 84.62\% to 65.98\%. These results show that PERSIST retains its advantage when the ID distribution includes substantial covariate shifts.

\subsection{Class Consistency Across Transitions}

\begin{figure*}[t]
\centering
\includegraphics[width=0.96\textwidth]{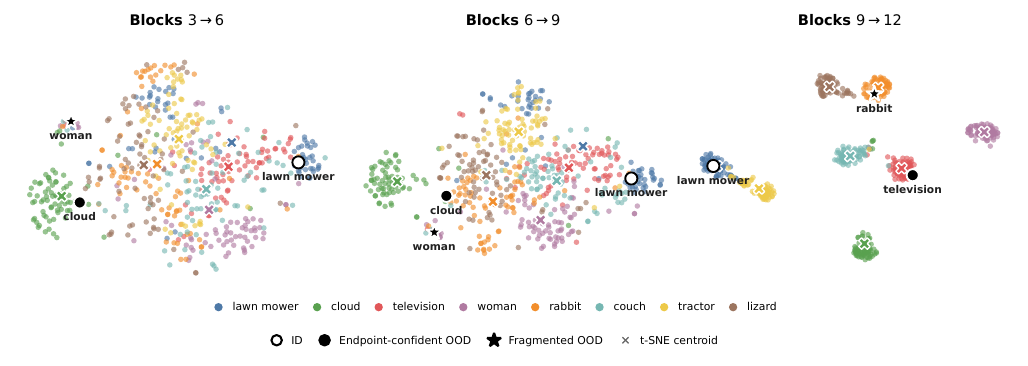}
\caption{Representative ID and OOD trajectories across transitions
$3\!\rightarrow\!6$, $6\!\rightarrow\!9$, and $9\!\rightarrow\!12$ on
CIFAR-100. The ID example retains a coherent class explanation, whereas the
OOD examples switch across depth.}
\label{fig:fragmentation}
\medskip
\includegraphics[width=0.96\textwidth]{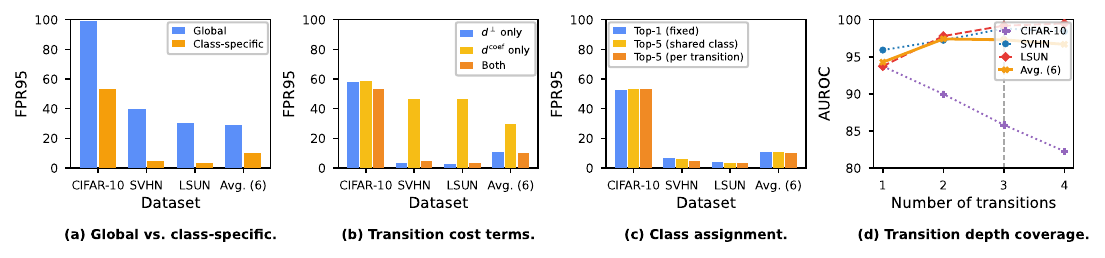}
\caption{Transition-only ablations with CIFAR-100 as ID, comparing (a) class
conditioning, (b) transition cost terms, (c) class assignment, and (d) depth
coverage. Avg.\ (6) denotes the mean over six OOD datasets. The vertical
dashed line in (d) marks the default three-transition setting.}
\label{fig:internal_ablation}
\end{figure*}

We examine whether a single candidate class can explain all three transitions, and how this differs between CIFAR-100 ID samples and OOD samples. Figure~\ref{fig:fragmentation} shows an ID example whose best-fitting class stays the same across transitions and two OOD examples whose best-fitting classes change. In a balanced pool with equal numbers of samples from the six OOD datasets, the best-fitting class changes at least once for 78.51\% of samples, compared with 46.16\% of CIFAR-100 test samples.

A class switch can occur between nearly tied candidates. To measure the cost of requiring a single class across the three transitions, we report the semantic path fragmentation score \(F(x)\) defined in Equation~\ref{eq:fragmentation}. The median \(F(x)\) is 0.390 for the balanced OOD pool and 0.000 for ID samples. Across individual OOD datasets, the median ranges from 0.320 on CIFAR-10 to 0.448 on Tiny ImageNet.

\FloatBarrier

\subsection{Ablation Studies}

We use the supervised ViT-B/16 with CIFAR-100 as ID and report averages
over six OOD datasets in Tables~\ref{tab:component_ablation}
and~\ref{tab:matched_controls}.

\paragraph{Transition evidence provides the primary detection signal.}
As shown in Table~\ref{tab:component_ablation}, transition evidence alone achieves 96.95\% AUROC and 10.26\% FPR95, substantially outperforming LogitGap alone. Simply summing the two negative log tail probabilities slightly degrades performance. Taking their maximum, as in Equation~\ref{eq:persist-score}, improves AUROC to 97.81\% and reduces FPR95 to 9.27\%.

\begin{table}[!ht]
\centering
\captionsetup{skip=5pt}
\scriptsize
\setlength{\tabcolsep}{1.2pt}
\begin{tabular*}{\columnwidth}{@{\extracolsep{\fill}}lcccc@{}}
\toprule
\textbf{Setting} &
\shortstack{\textbf{Trans.}\\\textbf{Evidence}} &
\textbf{LogitGap} &
\textbf{AUROC} $\uparrow$ &
\textbf{FPR95} $\downarrow$ \\
\midrule
LogitGap only
& & \checkmark & 94.32 & 27.62 \\
Transition only
& \checkmark & & 96.95 & 10.26 \\
Additive fusion
& \checkmark & \checkmark & 96.86 & 10.46 \\
\textbf{PERSIST}
& \checkmark & \checkmark &
\textbf{97.81} & \textbf{9.27} \\
\bottomrule
\end{tabular*}
\caption{Score components and fusion on CIFAR-100. All settings use ID calibration.}
\label{tab:component_ablation}
\end{table}

\begin{table}[!ht]
\centering
\captionsetup{skip=5pt}
\scriptsize
\setlength{\tabcolsep}{1.2pt}
\begin{tabular*}{\columnwidth}{@{\extracolsep{\fill}}llrr@{}}
\toprule
\textbf{Representation} & \textbf{Method} & \textbf{AUROC} $\uparrow$ & \textbf{FPR95} $\downarrow$ \\
\midrule
CLS states & Ours & 96.41 & 16.29 \\
Transitions & Mahalanobis & 96.16 & 19.19 \\
Transitions & X-Maha & 95.69 & 19.65 \\
Transitions & Ours & \textbf{97.81} & \textbf{9.27} \\
\bottomrule
\end{tabular*}
\caption{Comparison of representations and scoring methods on CIFAR-100.}
\label{tab:matched_controls}
\end{table}

\paragraph{Transition representations and scoring methods.}
In Table~\ref{tab:matched_controls}, we compare CLS states and transitions using the same scoring and fusion rules.
For the CLS-state control, we refit the class-conditional models on normalized CLS states from blocks 6, 9, and 12.
Replacing transitions with these states lowers mean AUROC from 97.81\% to 96.41\% and raises mean FPR95 from 9.27\% to 16.29\%.
We then compare scoring methods on the same transition features.
PERSIST achieves higher mean AUROC than both Mahalanobis and X-Maha and yields 9.27\% mean FPR95, compared with 19.19\% and 19.65\% for the two controls, respectively.

\paragraph{Class conditioning substantially improves detection.}
Figure~\ref{fig:internal_ablation}(a) shows that fitting separate transition models for each class reduces FPR95 on all three displayed datasets. In a matched comparison with LogitGap fusion, replacing class-specific models with a global model reduces average AUROC from 97.86\% to 95.92\% and increases average FPR95 from 8.83\% to 17.94\% across six OOD datasets.

\paragraph{The off-subspace residual captures most of the transition evidence.}
As shown in Figure~\ref{fig:internal_ablation}(b), \(d^\perp\) alone achieves a substantially lower average FPR95 than \(d^{\mathrm{coef}}\) alone. Combining both terms further reduces average FPR95, with the largest improvement among the three displayed datasets observed on CIFAR-10.

\paragraph{Per-transition matching yields modest gains.}
Figure~\ref{fig:internal_ablation}(c) compares fixed Top-1, shared-class Top-5, and per-transition Top-5. Both Top-5 strategies use the same five candidate classes. Shared-class matching selects one class for the entire path, while per-transition matching selects the best-fitting class independently for each transition. Per-transition matching yields the lowest mean FPR95 across the six OOD datasets. Its gains are more apparent on SVHN and LSUN, and all three strategies perform similarly on CIFAR-10.

\paragraph{Two and three transitions yield similar mean AUROC.}
We fixed blocks 3, 6, 9, and 12 as the default before OOD evaluation.
In Figure~\ref{fig:internal_ablation}(d), we start with \(9\to12\) and successively add \(6\to9\), \(3\to6\), and \(0\to3\).
Block 0 denotes the CLS representation entering the first Transformer block.
Mean AUROC across the six OOD datasets rises from one to two transitions and changes little with a third.
On CIFAR-10, AUROC declines as earlier transitions are added.
Adding \(0\to3\) has little effect on SVHN and LSUN.

\section{Conclusion}

PERSIST is an ID-only post-hoc detector that scores each inter-layer
transition against the typical patterns of the classifier's top predicted
classes. It combines the accumulated mismatch with a score from the final
logits, using held-out ID data for calibration. PERSIST achieves strong
overall performance on CIFAR-100 and ImageNet-1K with supervised ViT and
frozen CLIP under standard OOD evaluation, and on ImageNet-1K with frozen
CLIP under the full-spectrum protocol. Ablations on CIFAR-100 show that
class conditioning and inter-layer transitions both contribute to detection.
The trajectory analysis further shows that OOD samples in the balanced set
tend to exhibit greater semantic path fragmentation than CIFAR-100 ID samples.

\section*{Acknowledgments}

This work is supported by the National Natural Science Foundation of China (22673056 and 92370127).

\bibliography{aaai2027}


\end{document}